\documentclass[10pt,twocolumn,letterpaper]{article} 

\newif\ifrssformat

\makeatletter
\@ifclassloaded{IEEEtran}{\rssformattrue}{\rssformatfalse}
\makeatother

\ifrssformat
    \usepackage{times}
    \usepackage[numbers]{natbib}
    \usepackage{multicol}
    \usepackage[bookmarks=true]{hyperref}
    \usepackage{amsmath}
    \usepackage{graphicx}
    \usepackage[caption=false,font=footnotesize]{subfig}
    \usepackage{bm}
    \usepackage{booktabs}
    \usepackage{tabularx}
    \usepackage{xcolor}
    \usepackage{balance}
    \usepackage{multirow}
\else
    \usepackage[pagenumbers]{cvpr}

    \definecolor{cvprblue}{rgb}{0.21,0.49,0.74}
    \usepackage[pagebackref,breaklinks,colorlinks,
                allcolors=cvprblue]{hyperref}
    \usepackage{bm}
    \usepackage{tabularx}
    \usepackage{balance}
    \usepackage{multirow}

    \def\confName{CVPR}
    \def\confYear{2027}
\fi

\title{LORE: Streaming 3D Reconstruction with Local Recurrent Memory}

\author{%
  Haolong Li \qquad Joerg Stueckler\\
  Intelligent Perception in Technical Systems\\
  University of Augsburg, Germany\\
  {\small\ttfamily \{haolong.li,joerg.stueckler\}@uni-a.de}%
}

\begin{document}

\maketitle

\begin{abstract}
Mobile robots need to estimate their motion and reconstruct nearby geometry from continuous observation streams while keeping computation and memory use bounded in each time step. Recurrent geometry models compress an expanding image observation history into a fixed-size state, but often exhibit drift on long trajectories. While recent methods refine state updates to better preserve historical context, we reconsider what the state should retain. We introduce LORE, which uses local geometric supervision to train its recurrent state as observer-centric working memory. We demonstrate that the state implicitly re-anchors as the camera moves, retaining nearby geometry while gradually forgetting regions that leave view. In our experiments, our method improves long-horizon prediction accuracy over prior recurrent approaches without additional memory-management modules or specialized update rules.
Project page: \url{https://embodiedvision.github.io/lore/}.
\end{abstract}

\ifrssformat
    \IEEEpeerreviewmaketitle
\fi

\section{Introduction}
\label{sec:intro}

Reconstructing scene geometry and estimating camera motion from images are fundamental problems in computer vision, with applications in robotics~\citep{fankhauser2018probabilistic, fang2020graspnet}, augmented reality~\citep{newcombe2011kinectfusion}, and novel-view synthesis~\citep{mildenhall2020nerf,kerbl2023gaussian}.
Recent geometry foundation models have combined large-scale training with transformer architectures~\citep{vaswani2017attention} to directly predict dense geometry and camera parameters from images~\citep{wang2024dust3r,wang2025vggt,wang2026pi3,lin2025da3}. Despite their strong geometric prediction capabilities, these models are primarily designed for reconstruction from finite image sets, rather than continuous, potentially unbounded image streams.
For embodied agents navigating through an environment, sequential observations need to be integrated with relevant historical context while keeping computation and memory use bounded.

Streaming geometry models address this challenge through different temporal memory mechanisms. One line of work adapts offline geometry foundation models by caching historical keys and values (KV-cache)~\citep{zhuo2026streamvggt,lan2025stream3r, yuan2026infinitevggt}. To mitigate the long-sequence degradation, LingBot-Map methods~\citep{chen2026geometric, chen2026reconsolid} combine sliding-window attention with initial anchor frames and a growing trajectory memory to limit drift. Other methods predict relative poses and local point maps, reducing the need to extrapolate beyond the pose range seen during training~\citep{cheng2026longstream,tao2026anchor3r,han2026abot}.
Recurrent approaches instead compress past observations into a fixed-size latent state, enabling constant per-frame computational cost and constant memory usage during inference.
CUT3R~\citep{wang2025cut3r} updates this state online and captures the full geometry context to estimate camera poses and reconstruct the scene in the first camera frame, but exhibits substantial drift on long trajectories. Follow-up works attribute this drift in part to the loss or corruption of historical information and refines the state update to balance retention and adaptation~\citep{chen2026ttt3r,dong2026memix,ren2026afg,li2026bat3r,jin2026filt3r,deng2026ssr}.

We ask what a fixed-size state should retain as the observed scene grows. Retaining full geometry supports implicit loop closure when the camera revisits a region~\citep{wang2025cut3r, chen2026ttt3r}. On long trajectories through large environments, however, revisits may be rare, and nearby, overlapping views often provide the most relevant context for incremental estimation. We hypothesize that a compact state can better support long-horizon prediction as local geometric working memory anchored to the moving camera.
Our method therefore replaces fixed-reference predictions with relative poses and local point maps, both supervised in the preceding camera frame. This supervision encourages the state to encode nearby geometry as the camera moves, without explicitly transforming its latent features. The global trajectory is obtained by composing the relative poses, and the global reconstruction is obtained by transforming the local point maps into a common frame using the resulting poses. 
The resulting local recurrent state aligns with the body-fixed frames commonly used in robotic kinematics and control~\citep{lynch2017modernrobotics} and could be better suited for downstream control tasks than a representation anchored in the global frame. 
In summary, our contributions are:
\begin{itemize}
\item We introduce LORE, a streaming geometry model that adapts CUT3R's latent state to serve as \underline{lo}cal \underline{re}current working memory.
\item Our method uses local supervision to encourage the recurrent state to summarize local context and implicitly re-anchor as the camera moves.
\item We demonstrate that LORE substantially improves long-horizon prediction over prior recurrent models on several benchmarks including data from a quadruped robot~\cite{frey2026grandtour}.
\end{itemize}
\section{Related Work}
\label{sec:relatedwork}

\subsection{Geometry Foundation Models}
\label{sec:rw_geometry_foundation}
Recent advances in geometry foundation models have shifted 3D reconstruction toward direct prediction of dense scene geometry. 
DUSt3R~\citep{wang2024dust3r} introduces direct point-map regression from uncalibrated image pairs in a shared coordinate frame, while MASt3R~\citep{leroy2024mast3r} proposes geometry-aware descriptors for image matching.
Moving beyond pairwise reconstruction, VGGT~\citep{wang2025vggt} scales joint camera and geometry prediction to hundreds of views with a feed-forward transformer, anchoring reconstruction to a designated reference view. Depth Anything 3~\citep{lin2025da3} adopts a joint depth-and-ray representation.
In contrast, $\pi^3$~\citep{wang2026pi3} combines a permutation-equivariant architecture with camera-local point maps and relative-pose supervision, eliminating the need for a designated reference view. These models are not explicitly designed for streaming reconstruction with bounded memory and computational cost.

\subsection{Streaming Geometry Models}
\label{sec:rw_streaming_geometry}
Streaming geometry models process incoming frames incrementally. Based on their primary temporal-memory mechanisms, these approaches can be loosely grouped into KV-cache-based and recurrent state models.
\paragraph{KV-cache-based streaming models.}
StreamVGGT~\citep{zhuo2026streamvggt} distills VGGT into a causal streaming model, while STream3R~\citep{lan2025stream3r} adapts DUSt3R and VGGT to causal reconstruction through end-to-end geometric supervision.
LingBot-Map~\citep{chen2026geometric} combines sliding-window attention with fixed initial anchors and a compact, growing trajectory memory, significantly reducing long-range drift.
These methods directly regress camera poses relative to the first frame, which can make long-range pose estimation increasingly challenging~\citep{cheng2026longstream}. LongStream~\citep{cheng2026longstream} identifies this fixed-reference regression and attention-sink effects as key contributors to long-horizon drift, addressing them through keyframe-relative prediction with train–inference-consistent attention.
Anchor3R~\citep{tao2026anchor3r} uses the current frame as a transient anchor for window-relative pose and geometry prediction. 
HorizonStream~\citep{cheng2026horizonstream} combines sliding-window attention with global fast-weight memory and fuses local relative-pose predictions.
$R^3$~\citep{xu2026r3} predicts confidence-weighted dense pairwise transformations from a causal DA3 backbone with a bounded keyframe bank. ABot-Recon~\citep{han2026abot} predicts local point maps and adjacent-frame poses within a fixed causal window. It combines composition-aware pose supervision with temporal rotation refinement and achieves strong long-horizon performance. These methods highlight the value of local relative prediction for long-horizon reconstruction. While our method adopts a similar prediction formulation, we focus on maintaining a compact recurrent state as local geometric working memory anchored to the moving observer.

\paragraph{Recurrent state models.}
\begin{figure*}[t]
    \centering
    \subfloat[CUT3R.\label{fig:cut3r-update}]{%
        \includegraphics[width=0.49\textwidth]{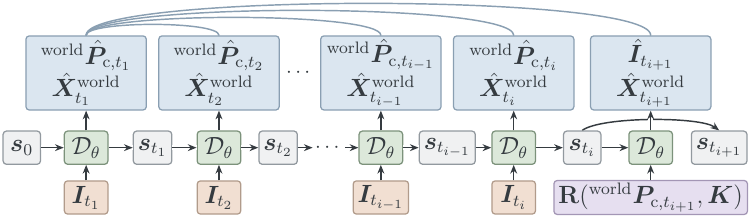}}%
    \hspace{4pt}
    \subfloat[LORE.\label{fig:lore-update}]{%
        \includegraphics[width=0.49\textwidth]{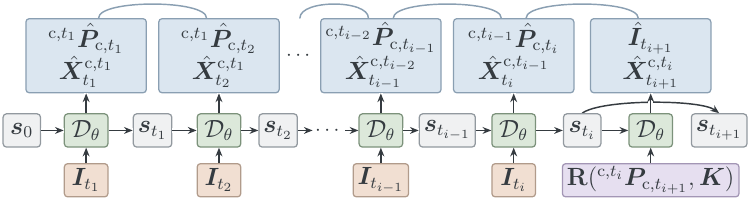}}
    \caption{{Recurrent state updates in CUT3R and LORE.} 
Both models update the scene state with each incoming image.
(a) CUT3R predicts camera poses and cross-view point maps relative to the first camera frame.
(b) LORE predicts them relative to the preceding camera frame, so the reference advances with each image.}
    \label{fig:recurrent-update}
\end{figure*}
CUT3R~\citep{wang2025cut3r} compresses incoming observations into a fixed-size scene state to predict camera-local geometry as well as point maps and poses in the first camera frame. It is demonstrated that its state captures global context by enabling more accurate reconstruction when CUT3R revisits the same images using the final state from a first pass.
However, compressing an expanding observation history into a fixed-capacity state introduces a fundamental trade-off between preserving historical geometric information and incorporating new observations, potentially leading to catastrophic forgetting and long-horizon drift~\citep{chen2026ttt3r}. 
A growing body of work addresses this challenge by refining recurrent state updates. TTT3R~\citep{chen2026ttt3r} interprets the recurrent state as fast weights adapted at test time and introduces training-free, confidence-guided update rates to balance memory retention and adaptation. It improves long-horizon prediction accuracy, with results suggesting that better retention of historical information facilitates better implicit online loop closure.
TTSA3R~\citep{zheng2026ttsa3r} and ReCal3R~\citep{li2026recal3r} further adapt update rates based on spatiotemporal changes and state reliability, respectively.
MeMix~\citep{dong2026memix} selectively updates memory patches, while adaptive frame gating~\citep{ren2026afg} regulates the contribution of individual observations.
MUT3R~\citep{shen2025mut3r} introduces motion-aware attention gating to prevent dynamic objects from corrupting recurrent state updates, while SSR~\citep{deng2026ssr} regularizes state updates using historical state affinities to encourage a manifold-consistent trajectory.
FILT3R~\citep{jin2026filt3r} formulates recurrent state updates as adaptive Kalman filtering in latent token space, propagating per-token uncertainty and estimating process noise from temporal state changes to balance historical information retention and new observations. BAT3R~\citep{li2026bat3r} combines state innovation gating to limit its representational drift with Bayesian-guided state updates.
Other approaches extend the memory architecture~\citep{li2025wint3r,wu2025point3r,liu2026mem3r} or align submaps through optimization~\citep{lin2026scal3rpose}.
LORE retains CUT3R architecture's simplicity but changes what its state is trained to encode. Local supervision encourages the fixed-size state to serve as geometric working memory anchored to the moving camera.

\section{Method}
\label{sec:method}

\begin{figure}[t]
    \centering
    \subfloat[Setup.\label{fig:state-start-gap-setup}]{%
        \includegraphics[height=1.4in]{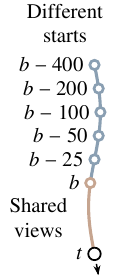}}%
    \hfill
    \subfloat[State cosine similarity.\label{fig:state-start-gap-cosine}]{%
        \includegraphics[height=1.4in]{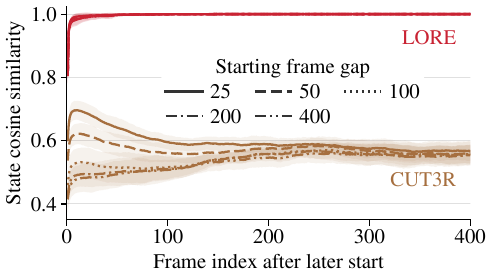}}
    \caption{{State similarity across sequence starts.}
    (a) Streams start at six positions along one trajectory and share all
    observations from frame $b$ onward.
    (b) Results are averaged over ten ScanNet test sequences; shading indicates
    $\pm 1$ standard deviation across sequences. }
    \label{fig:state-start-gap}
\end{figure}

\begin{figure*}[t]
    \centering
    \includegraphics[width=\textwidth]{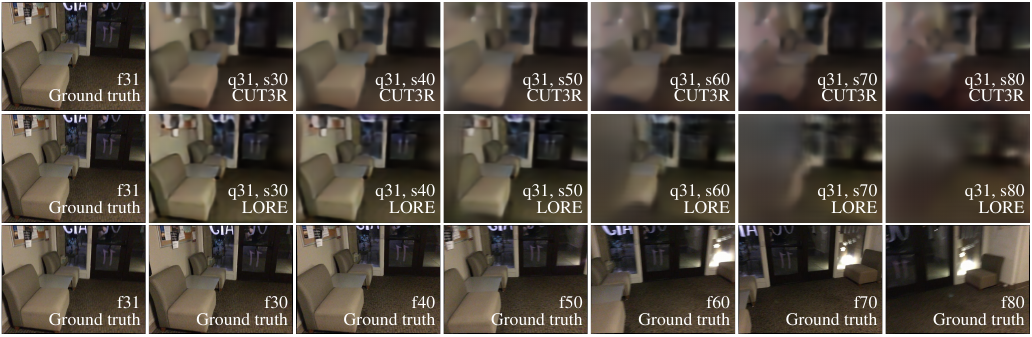}
    \caption{{Fixed-view RGB prediction on a ScanNet test sequence from evolving states.}
    The frame~31 ray map queries later states to predict RGB at frame~31. 
    LORE gradually loses detail in regions that leave the camera's field of view, with blur eventually extending across the entire image. CUT3R retains information about these regions, but its predictions exhibit increasing global blur over time.
    }
    \label{fig:fixed-frame-rgb-query}
\end{figure*}


\subsection{Background on Recurrent Streaming Methods}
\label{sec:method_recurrent}
CUT3R~\citep{wang2025cut3r} processes images online using a fixed-size scene state $\bm s$ represented by a set of tokens. For each incoming image $\bm I_t$, a shared encoder extracts image tokens:
\begin{equation}
    \bm F_t=\mathrm{Encoder}(\bm I_t).
    \label{eq:method_encoder}
\end{equation}
A pose query $\bm z$ is prepended to the image tokens. 
Starting from learned initial state tokens~$\bm s_0$, two transformer decoders cross-attend each other to exchange information
\begin{equation}
    ([\bm z'_t,\bm F'_t],\bm s_t)
    =\mathrm{Decoders}([\bm z,\bm F_t],\bm s_{t-1}).
\end{equation}
State tokens attend to the input tokens to incorporate new observations, while image and pose tokens attend to the state to retrieve historical context. Prediction heads then recover point maps $\hat{\bm X}_t$, confidence maps $\bm C_t$, and the camera pose $\hat{\bm P}$:
\begin{align}
    \hat{\bm X}_t^{\mathrm{self}},\bm C_t^{\mathrm{self}}
        &=\mathrm{Head}_{\mathrm{self}}(\bm F'_t),
        \label{eq:method_self_head}\\
    \hat{\bm X}_t^{\mathrm{world}},\bm C_t^{\mathrm{world}}
        &=\mathrm{Head}_{\mathrm{cross}}(\bm F'_t,\bm z'_t),
        \label{eq:method_world_head}\\
    ^{\mathrm{world}}\hat{\bm P}_{\mathrm{c},t}&=\mathrm{Head}_{\mathrm{pose}}(\bm z'_t).
        \label{eq:method_pose_head}
\end{align}
The self-view point map is expressed in the current camera frame. The cross-view point map is expressed in the first camera frame, which defines the world reference, and the predicted pose maps the current camera frame into this reference. CUT3R can also predict color images from ray maps~$\bm R$ computed using known global camera pose and intrinsics. A dedicated encoder processes each ray map, $\bm F_r=\mathrm{Encoder}_{\mathrm{r}}(\bm R)$, and a color head predicts the corresponding image, $\hat{\bm I_r}=\mathrm{Head}_{\mathrm{color}}(\bm F'_r)$, while sharing the same decoders as the geometry branch.

The recurrent state compresses the full geometric context and anchors at the intial frame. 
This formulation enables online reconstruction with constant per-frame computation and constant inference memory, but its accuracy can degrade substantially over long sequences. Prior work~\citep{chen2026ttt3r,zheng2026ttsa3r} associates this degradation with state forgetting as incoming observations repeatedly modify the state. To mitigate the state forgetting, several approaches regulate these updates using an adaptive gate $\beta_t$ to downweight state updates, balancing the retention of historical context with the incorporation of new observations.:
\begin{equation}
    \begin{aligned}
        \bm s_t={}&\bm s_{t-1}\\
        &+\beta_t\odot\left[
            \mathrm{softmax}\!\left(
                {\bm Q_{\bm s_{t-1}}\bm K_{[\bm z,\bm F_t]}^\top}
            \right)\bm V_{[\bm z,\bm F_t]}
        \right].
    \end{aligned}
    \label{eq:method_ttt_update}
\end{equation}
Here, $\bm Q$, $\bm K$, and $\bm V$ denote query, key, and value projections, and $\odot$ denotes element-wise multiplication. 
Another factor contributing to long-sequence degradation is state overfitting: training on short sequences can make the model specialize to the state distributions encountered during training, whereas longer inference sequences may produce unfamiliar states~\citep{chen2026ttt3r,buitrago2025understanding}. TTT3R further reports that periodically resetting the state to its initial value can alleviate this issue and reduce drift~\citep{chen2026ttt3r}.

\subsection{Local Geometric Working Memory}
\label{sec:method_local}
When consecutive views overlap sufficiently, we argue that local geometry provides the most relevant context for incremental reconstruction and pose estimation. LORE therefore uses the recurrent state as local geometric working memory whose reference moves with the camera. It retains CUT3R's encoder, coupled decoders, and self-view branch, but supervises the cross-view point map and pose in Eqs.~\eqref{eq:method_world_head} and~\eqref{eq:method_pose_head} in the preceding camera frame~(Fig.~\ref{fig:recurrent-update}):
\begin{align}
    \hat{\bm X}_t^{\mathrm{c},t-1},\bm C_t^{\mathrm{c},t-1}
        &=\mathrm{Head}_{\mathrm{cross}}(\bm F'_t,\bm z'_t),
        \label{eq:method_local_head}\\
    ^{\mathrm{c}, t-1}\hat{\bm P}_{\mathrm{c},t}&=\mathrm{Head}_{\mathrm{pose}}(\bm z'_t).
        \label{eq:method_local_pose_head}
\end{align}
The global trajectory is recovered by composing the relative poses, and the scene is reconstructed by transforming local point maps into a common frame. We also retain the color-prediction branch and compute the ray map query with the relative pose to the preceding frame.
Local supervision encourages the state to carry relevant geometry into the next frame without explicitly transforming its latent features. TTT3R and its successors use adaptive gating to limit forgetting. LORE fixes $\beta=1$, allowing the update to override information in the state without downweighting the updates.
Predicting in the preceding camera frame also reduces the need to extrapolate beyond the pose range seen during training, which may improve length generalization as recent KV-cache methods also suggest~\citep{cheng2026longstream,han2026abot}.

To test how strongly LORE's recurrent state depends on the starting frame and prior observations, we run inference from six different starting frames in each of ten randomly selected ScanNet~\citep{dai2017scannet} test sequences. All six streams receive the same observations from the latest starting frame onward (Fig.~\ref{fig:state-start-gap-setup}).
At each shared frame, we compare each earlier-start state with the latest-start state using cosine similarity. For LORE, similarity rapidly approaches one, while CUT3R's states remain distinct (Fig.~\ref{fig:state-start-gap-cosine}). LORE's state thus becomes largely independent of the starting frame and earlier observations, consistent with a local representation that re-anchors as the camera moves.

Fig.~\ref{fig:fixed-frame-rgb-query} shows which geometry the state retains qualitatively on a ScanNet test sequence. We query states saved at successive time steps with the ray map for frame~31 to predict its RGB image. As the camera moves right (third row in Fig.~\ref{fig:fixed-frame-rgb-query}), LORE's predictions blur on the left, suggesting that the state gradually forgets regions that leave view. In contrast, CUT3R retains information about this region, but its predictions become increasingly blurred across the image over time, suggesting broader state degradation. We discuss these effects further in Sec.~\ref{sec:analysis}.

\subsection{Training Objective}
\label{sec:method_objective}
Following CUT3R~\citep{wang2025cut3r}, we write the main objective for a sequence of $N$ views as
\begin{equation}
    \mathcal L=\mathcal L_{\mathrm{conf}}+\mathcal L_{\mathrm{pose}}
        +\mathcal L_{\mathrm{rgb}}.
    \label{eq:method_total_loss}
\end{equation}

\paragraph{Point maps regression loss.}
Let $\hat{\mathcal X}$ collect the self-view and local cross-view point maps and $\mathcal C$ their confidence maps. For each supervised pair $(\hat{\bm x},c)\in(\hat{\mathcal X},\mathcal C)$, we compare the predicted point $\hat{\bm x}$ with its ground truth $\bm x$ in the same camera frame. The confidence-weighted $L_1$ loss is
\begin{equation}
    \mathcal L_{\mathrm{conf}}
    =\frac{1}{N}\sum_{(\hat{\bm x},c)}
    \left(
        \frac{1}{s}\left\|s^\ast\hat{\bm x}-\bm x\right\|_1
        -\alpha\log c
    \right),
    \label{eq:method_conf_loss}
\end{equation}
with $\alpha=0.2$.
Following $\pi^3$~\citep{wang2026pi3}, we fit one scale $s^\ast$ per clip to align predicted points with ground truth.
Both point map branches and all camera translations share $s^\ast$ and the ground-truth normalization factor $1/s$.

\paragraph{Pose loss.}
Let $\hat{\bm P}_t={}^{\mathrm{c},t-1}\hat{\bm P}_{\mathrm{c},t}$ denote the pose of RGB frame $t$ relative to the preceding RGB frame. Following ABot-Recon~\citep{han2026abot}, we supervise every valid pair $i<j$ through the composition
\begin{equation}
    \hat{\bm P}_{ij}=\hat{\bm P}_{i+1}\cdots\hat{\bm P}_j.
    \label{eq:method_pose_composition}
\end{equation}
As in CUT3R, we represent the pose by a unit quaternion $\hat{\bm q}_{ij}$ and a translation $\hat{\bm\tau}_{ij}$, with ground truth $\bm q_{ij}$ and~$\bm\tau_{ij}$. CUT3R uses $L_2$ distances between quaternions and between normalized translations. We measure rotation by the geodesic angle on $\mathrm{SO}(3)$, following $\pi^3$~\citep{wang2026pi3}, and translation by the mean absolute error over its three coordinates. The pairwise errors are
\begin{align}
    \ell_{\mathrm{rot}}^{i,j}
        &=2\arccos\!\left( |\hat{\bm q}_{ij}^{\top}\bm q_{ij}| \right),
        \label{eq:method_rotation_loss}\\
    \ell_{\mathrm{trans}}^{i,j}
        &=\frac{1}{3s}\left\|
        s^\ast\hat{\bm\tau}_{ij}-\bm\tau_{ij}
        \right\|_1.
        \label{eq:method_translation_loss}
\end{align}
The pose loss $\mathcal L_{\mathrm{pose}}$ aggregates both errors over all pairs $\mathcal P$, including adjacent frames
\begin{equation}
    \mathcal L_{\mathrm{pose}}
    =\frac{1}{|\mathcal P|}
    \sum_{(i,j)\in\mathcal P}
    \left(\ell_{\mathrm{trans}}^{i,j}
        +\ell_{\mathrm{rot}}^{i,j}\right).
    \label{eq:method_pose_loss}
\end{equation}
Gradients flow through the compositions, so longer intervals also supervise the individual pose predictions.

\paragraph{RGB loss.}
For the set $\mathcal Q$ of ray map queries, we minimize the mean squared error over all pixels and color channels
\begin{equation}
    \mathcal L_{\mathrm{rgb}}
    =\frac{1}{3HW|\mathcal Q|}\sum_{r\in\mathcal Q}
        \left\|\hat{\bm I}_r-\bm I_r\right\|_F^2,
    \label{eq:method_rgb_loss}
\end{equation}
where $H$ and $W$ are the image dimensions. This term is zero for clips without queries. Ray queries share the RGB-derived scale and do not enter pose composition. We evaluate these loss choices in Sec.~\ref{sec:abl}.

\section{Experiments}
\label{sec:experiments}
\begin{figure}[t]
    \centering
    \includegraphics[width=\columnwidth]{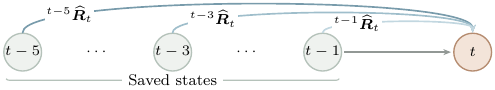}
    \caption{{Multi-gap rotation fusion.}
We average the global rotation estimates for frame $t$ on $\mathrm{SO}(3)$ using saved states at multiple temporal gaps (here, $\{1,3,5\}$).}
    \label{fig:multi-gap-rot-fusion}
\end{figure}
\subsection{Setup}
\paragraph{Implementation.}
We use CUT3R’s recurrent encoder decoder architecture~\citep{weinzaepfel2023crocov2}, with a persistent scene state of 768 tokens, each 768-dimensional. 
CUT3R uses a learned pose query for the first frame and retrieves subsequent queries from a separate pose memory branch. LORE removes this branch and uses five learned pose queries reused at each frame, reducing the total parameter count by approximately 19\%. At each frame, we average the five decoded query features to obtain \(\bm z'_t\) for the pose and cross-view point map heads.


\paragraph{Training.}
Our training setup and dataset selection largely follow CUT3R’s four-stage curriculum. Stage~1 trains from scratch for 100 epochs on four-frame clips at $224\times224$ resolution, using mainly static datasets. Stage~2 retains this resolution and clip length, adds dynamic scenes and partially annotated data, and runs for 35 epochs. Stage~3 replaces the linear dense-prediction heads with DPT~\citep{ranftl2021vision} heads and raises the maximum image side to 512 pixels, retaining four-frame clips. Stages~1, 2, and~3 use 8, 32, and 32 NVIDIA H100 GPUs, respectively, with 16 clips per GPU. CUT3R’s final stage freezes the encoder and trains the decoders and prediction heads on 4 to 64 views using truncated backpropagation through time. Our stage~4 instead uses 128-frame clips and full backpropagation through all recurrent steps. It runs on 32 H100 GPUs with one clip per GPU. Stages~1--3 use CUT3R’s dataset mixtures; stage~4 adapts public datasets from ABot-Recon’s training mixture~\citep{han2026abot} for the longer clips. None of the evaluation datasets are used during training.

\paragraph{Baselines.}
We evaluate recurrent methods with publicly available implementations and weights, including CUT3R~\citep{wang2025cut3r}, TTT3R~\citep{chen2026ttt3r}, TTSA3R~\citep{zheng2026ttsa3r}, MeMix~\citep{dong2026memix}, FILT3R~\citep{jin2026filt3r}, Mem3R~\citep{liu2026mem3r}, AFG~\citep{ren2026afg} and ReCal3R~\citep{li2026recal3r}.
For Mem3R and MeMix, we evaluate variants using both CUT3R and TTT3R state-update rules. For AFG, we evaluate both image-token-based (AFG-Img) and pose-token-based (AFG-Pose) gating variants. 
We also compare with recent feedforward KV-cache based methods: LingBot-Map~\citep{chen2026geometric}, LingBot-Map\,v2~\citep{chen2026reconsolid}, HorizonStream~\citep{cheng2026horizonstream}, and ABot-Recon~\citep{han2026abot}. 
In addition to our LORE base model, we evaluate multi-gap fusion (MG) variants as shown in Fig.~\ref{fig:multi-gap-rot-fusion}. Each variant caches a short window of recurrent states and predicts the current pose from states at the listed temporal previous indices, averaging the resulting rotations with equal weights. 
We evaluate gap sets $\{1,3\}$ and $\{1,3,5\}$.
All evaluations use one H100.

\subsection{Camera Pose Estimation}
Following prior work~\citep{cheng2026horizonstream, han2026abot}, we evaluate camera pose accuracy on KITTI~\citep{geiger2012kitti}, a long-horizon autonomous-driving dataset, and the outdoor datasets VBR~\citep{brizi2024vbr} and Oxford Spires~\citep{tao2025spires}, using a frame stride of 1. We also evaluate ten GrandTour sequences~\citep{frey2026grandtour}, captured by a quadruped robot and comprising a mix of long indoor and outdoor sequences. After Sim(3) alignment, we report RMSE of absolute trajectory error (ATE) and relative pose error in translation ($\mathrm{RPE}_t$) and rotation ($\mathrm{RPE}_r$). For GrandTour, we use ground-truth positions and report only ATE and translational RPE.

In Table~\ref{tab:pose_summary}, Reset reinitializes the state every 100 frames as in TTT3R, MG denotes multi-gap fusion, and green rows show loop-closure (LC) refinement.
Our base method LORE lowers ATE and RPE relative to the recurrent baselines on all four datasets. On KITTI, LORE with MG $\{1,3\}$ achieves the lowest ATE overall (17.72\,m), narrowly ahead of ABot-Recon (18.36\,m). On Oxford Spires, LORE with MG $\{1,3,5\}$ achieves the third-lowest ATE (4.81\,m), behind KV-cache methods LingBot-Map\,v2 (3.43\,m) and ABot-Recon (4.35\,m).
On VBR, LORE and its MG variants outperform the recurrent baselines but trail the KV-cache methods in ATE. VBR sequences are long (12,383 frames on average), so this gap may reflect accumulated drift from relying only on a local recurrent state. On GrandTour, both MG variants improve translational RPE over base LORE but slightly worsen ATE. This suggests that the selected gaps improve local motion estimates but may not provide sufficiently complementary information to reduce global trajectory error.
We evaluate loop-closure refinement for LORE alongside HorizonStream and ABot-Recon, using ABot-Recon’s loop closure detections and sparse SE(3) pose-graph optimizer. LORE predicts each relative loop pose by processing the two matched images in chronological order from a freshly initialized state. The baselines retain their native loop-constraint construction and weighting. After Sim(3) alignment, loop closure reduces ATE for all methods on all four datasets. Improvements are substantial on KITTI and VBR, but more modest on Oxford Spires and GrandTour.

\begin{table*}[t]
    \centering
    \scriptsize
    \setlength{\tabcolsep}{2pt}
    \caption{Mean trajectory errors across sequences. Bold and underlined entries mark the best and second-best available values.
    LORE improves over recurrent state methods and is on par with KV-cache methods.
    }
    \label{tab:pose_summary}
    \begin{tabularx}{\textwidth}{c@{\hspace{6pt}}l*{11}{>{\centering\arraybackslash}X}}
        \toprule
        & & \multicolumn{3}{c}{\shortstack{KITTI\\Avg.~2,109 frames}} & \multicolumn{3}{c}{\shortstack{Oxford Spires\\Avg.~3,838 frames}} & \multicolumn{3}{c}{\shortstack{VBR\\Avg.~12,383 frames}} & \multicolumn{2}{c}{\shortstack{GrandTour\\Avg.~3,529 frames}} \\
        \cmidrule(lr){3-5}\cmidrule(lr){6-8}\cmidrule(lr){9-11}\cmidrule(l){12-13}
        & Method & \shortstack{ATE\,m$\downarrow$} & \shortstack{$\mathrm{RPE}_r^{\circ}\downarrow$} & \shortstack{$\mathrm{RPE}_{t}$\,m$\downarrow$} & \shortstack{ATE\,m$\downarrow$} & \shortstack{$\mathrm{RPE}_r^{\circ}\downarrow$} & \shortstack{$\mathrm{RPE}_{t}$\,m$\downarrow$} & \shortstack{ATE\,m$\downarrow$} & \shortstack{$\mathrm{RPE}_r^{\circ}\downarrow$} & \shortstack{$\mathrm{RPE}_{t}$\,m$\downarrow$} & \shortstack{ATE\,m$\downarrow$} & \shortstack{$\mathrm{RPE}_{t}$\,m$\downarrow$} \\
        \midrule
        \multirow{13}{*}{\rotatebox[origin=c]{90}{Recurrent}}
        & CUT3R & 204.39 & 3.877 & 2.919 & 31.30 & 1.096 & 0.293 & 99.55 & 1.634 & 0.507 & 16.61 & 0.725 \\
        & CUT3R-Reset & 92.27 & 0.552 & 0.656 & 14.35 & 0.390 & 0.047 & 73.52 & 0.750 & 0.113 & 11.78 & 0.997 \\
        & TTT3R & 183.32 & 3.902 & 3.387 & 23.75 & 1.518 & 0.347 & 99.36 & 2.976 & 0.540 & 16.49 & 0.820 \\
        & TTT3R-Reset & 71.24 & 0.488 & 0.600 & 9.35 & 0.581 & 0.041 & 65.50 & 0.814 & 0.102 & 8.75 & 0.715 \\
        & TTSA3R & 169.33 & 4.511 & 3.839 & 23.87 & 2.891 & 0.309 & 101.18 & 2.787 & 0.483 & 13.80 & 0.686 \\
        & MeMix-CUT3R & 204.09 & 4.058 & 3.187 & 32.01 & 1.858 & 0.253 & 99.62 & 1.588 & 0.467 & 16.60 & 0.703 \\
        & MeMix-TTT3R & 189.10 & 4.104 & 3.659 & 23.60 & 2.661 & 0.324 & 97.40 & 3.320 & 0.733 & 16.59 & 0.732 \\
        & FILT3R & 171.51 & 5.765 & 3.998 & 22.00 & 2.611 & 0.325 & 98.38 & 4.118 & 0.590 & 15.39 & 0.726 \\
        & Mem3R-CUT3R & 200.54 & 3.786 & 3.309 & 31.62 & 0.969 & 0.272 & 99.89 & 1.902 & 0.570 & 16.94 & 0.649 \\
        & Mem3R-TTT3R & 183.56 & 5.111 & 4.263 & 22.06 & 2.361 & 0.420 & 97.68 & 5.319 & 0.639 & 16.06 & 0.678 \\
        & AFG-Img & 172.46 & 5.073 & 4.169 & 22.12 & 1.828 & 0.355 & 101.57 & 4.636 & 0.548 & 15.13 & 0.793 \\
        & AFG-Pose & 193.31 & 6.430 & 3.768 & 18.26 & 3.104 & 0.499 & 94.26 & 5.242 & 0.935 & 13.71 & 0.654 \\
        & ReCal3R & 173.04 & 5.696 & 5.379 & 20.79 & 2.804 & 0.378 & 97.86 & 4.102 & 0.716 & 15.32 & 0.818 \\
        \midrule
        \multirow{6}{*}{\rotatebox[origin=c]{90}{KV-cache}}
        & LingBot-Map & 24.11 & 0.722 & 2.859 & 5.72 & 2.188 & 0.497 & 31.14 & 4.270 & 2.722 & \textbf{2.92} & 0.487 \\
        & LingBot-Map\,v2 & 18.70 & 0.183 & 0.758 & \textbf{3.43} & 0.430 & 0.124 & \textbf{16.67} & 1.480 & 0.651 & \underline{2.95} & \underline{0.278} \\
        & HorizonStream & 22.50 & 0.166 & 0.106 & 8.80 & 0.204 & 0.033 & \underline{29.22} & \underline{0.602} & \textbf{0.039} & 9.07 & 0.502 \\
        & \textcolor{green!50!black}{\quad + LC} & \textcolor{green!50!black}{16.35} & \textcolor{green!50!black}{0.177} & \textcolor{green!50!black}{\underline{0.090}} & \textcolor{green!50!black}{7.95} & \textcolor{green!50!black}{0.204} & \textcolor{green!50!black}{0.034} & \textcolor{green!50!black}{\underline{14.56}} & \textcolor{green!50!black}{\underline{0.605}} & \textcolor{green!50!black}{\textbf{0.037}} & \textcolor{green!50!black}{8.87} & \textcolor{green!50!black}{0.494} \\
        & ABot-Recon & 18.36 & \textbf{0.096} & 0.104 & \underline{4.35} & \textbf{0.119} & 0.020 & {29.87} & \textbf{0.595} & \underline{0.042} & {5.03} & \textbf{0.259} \\
        & \textcolor{green!50!black}{\quad + LC} & \textcolor{green!50!black}{13.56} & \textcolor{green!50!black}{\textbf{0.096}} & \textcolor{green!50!black}{0.102} & \textcolor{green!50!black}{\textbf{4.02}} & \textcolor{green!50!black}{\textbf{0.119}} & \textcolor{green!50!black}{\underline{0.020}} & \textcolor{green!50!black}{\textbf{9.97}} & \textcolor{green!50!black}{\textbf{0.595}} & \textcolor{green!50!black}{\textbf{0.037}} & \textcolor{green!50!black}{\textbf{5.01}} & \textcolor{green!50!black}{\textbf{0.259}} \\
        \midrule
        \multirow{6}{*}{\rotatebox[origin=c]{90}{Recurrent (ours)}}
        & LORE & 18.63 & 0.113 & \textbf{0.080} & 7.19 & 0.155 & \underline{0.019} & 46.20 & 0.619 & 0.061 & 7.68 & 0.452 \\
        & \textcolor{green!50!black}{\quad + LC} & \textcolor{green!50!black}{10.00} & \textcolor{green!50!black}{0.114} & \textcolor{green!50!black}{\textbf{0.076}} & \textcolor{green!50!black}{6.37} & \textcolor{green!50!black}{0.155} & \textcolor{green!50!black}{\textbf{0.018}} & \textcolor{green!50!black}{22.04} & \textcolor{green!50!black}{0.627} & \textcolor{green!50!black}{0.045} & \textcolor{green!50!black}{\underline{}{7.47}} & \textcolor{green!50!black}{0.438} \\
        & LORE-MG $\{1,3\}$ & \textbf{17.72} & \underline{0.111} & \textbf{0.080} & 5.49 & \underline{0.144} & \textbf{0.018} & 45.03 & 0.612 & 0.060 & 7.89 & 0.414 \\
        & \textcolor{green!50!black}{\quad + LC} & \textcolor{green!50!black}{\textbf{8.94}} & \textcolor{green!50!black}{\underline{0.112}} & \textcolor{green!50!black}{\textbf{0.076}} & \textcolor{green!50!black}{4.93} & \textcolor{green!50!black}{\underline{0.144}} & \textcolor{green!50!black}{\textbf{0.018}} & \textcolor{green!50!black}{22.38} & \textcolor{green!50!black}{0.628} & \textcolor{green!50!black}{0.045} & \textcolor{green!50!black}{7.67} & \textcolor{green!50!black}{0.400} \\
        & LORE-MG $\{1,3,5\}$ & \underline{18.34} & 0.169 & \underline{0.081} & {4.81} & 0.148 & \textbf{0.018} & 44.24 & 0.621 & 0.060 & 7.97 & {0.385} \\
        & \textcolor{green!50!black}{\quad + LC} & \textcolor{green!50!black}{\underline{9.03}} & \textcolor{green!50!black}{0.170} & \textcolor{green!50!black}{\textbf{0.076}} & \textcolor{green!50!black}{\underline{4.35}} & \textcolor{green!50!black}{0.148} & \textcolor{green!50!black}{\textbf{0.018}} & \textcolor{green!50!black}{22.41} & \textcolor{green!50!black}{0.633} & \textcolor{green!50!black}{\underline{0.044}} & \textcolor{green!50!black}{7.75} & \textcolor{green!50!black}{\underline{0.371}} \\
        \bottomrule
    \end{tabularx}
\end{table*}

\subsection{3D Reconstruction}
Following ABot-Recon~\citep{han2026abot}, we report Chamfer distance~(CD) and F1 averaged across sequences. We resample predictions to the ground-truth pixel grid by nearest-neighbor interpolation and exclude cropped regions. Each sequence undergoes Sim(3) alignment to ground truth, voxel downsampling, and point-to-point ICP. On 7-Scenes~\citep{shotton2013scene} and TUM-Dynamic~\citep{sturm2012benchmark}, we score every frame with $4/512$\,m voxels and a $0.25$\,m F1 threshold. On Oxford Spires, we score every tenth frame with $0.05$\,m voxels and a $4$\,m threshold.

Table~\ref{tab:reconstruction} summarizes the mean reconstruction scores. On 7-Scenes, a small-scale indoor dataset, LORE improves on CUT3R but falls behind the strongest recurrent and KV-cache baselines.
TUM-Dynamic is a more spatially compact setting in which the camera moves in front of a table while people move through the scene. Prior recurrent methods perform strongly on TUM-Dynamic, while LORE lags by a substantial margin.
On Oxford Spires, which covers larger outdoor scenes, LORE outperforms all recurrent baselines. Multi-gap fusion further improves reconstruction on Oxford Spires, consistent with the lower pose drift reported in the previous section. 
The remaining gap to the strongest KV-cache methods may partly reflect differences in encoder training. These methods use pretrained image encoders, whereas LORE’s encoder is trained from scratch.
Among recurrent methods, the results suggest that retaining global context is particularly useful in compact scenes, including those with moving objects, while local memory is more effective on trajectories through larger environments. We discuss this trade-off in the next section.

\begin{table}[t]
    \centering
    \scriptsize
    \setlength{\tabcolsep}{3pt}
    \caption{Dense 3D reconstruction without loop closure. Bold and underlined values denote the best and second-best}
    \label{tab:reconstruction}
    \begin{tabular*}{\columnwidth}{@{\extracolsep{\fill}}c@{\hspace{6pt}}lrrrrrr@{}}
        \toprule
        & & \multicolumn{2}{c}{7-Scenes} & \multicolumn{2}{c}{TUM-Dynamic} & \multicolumn{2}{c}{Oxford Spires} \\
        & & \multicolumn{2}{c}{$\tau=0.25$ m} & \multicolumn{2}{c}{$\tau=0.25$ m} & \multicolumn{2}{c}{$\tau=4$ m} \\
        \cmidrule(lr){3-4}\cmidrule(lr){5-6}\cmidrule(l){7-8}
        & Method & CD $\downarrow$ & F1 $\uparrow$ & CD $\downarrow$ & F1 $\uparrow$ & CD $\downarrow$ & F1 $\uparrow$ \\
        \midrule
        \multirow{13}{*}{\rotatebox[origin=c]{90}{Recurrent}}
        & CUT3R & 0.15 & 80.68 & 0.10 & 90.63 & 8.55 & 38.29 \\
        & CUT3R-Reset & 0.09 & 90.69 & 0.10 & 91.25 & 4.83 & 59.79 \\
        & TTT3R & 0.10 & 88.44 & 0.07 & 93.95 & 6.77 & 46.81 \\
        & TTT3R-Reset & 0.07 & 94.04 & 0.08 & 92.44 & 3.01 & 74.59 \\
        & TTSA3R & 0.09 & 91.13 & 0.07 & 93.93 & 6.47 & 49.90 \\
        & MeMix-CUT3R & 0.16 & 79.18 & 0.11 & 90.46 & 7.45 & 44.01 \\
        & MeMix-TTT3R & 0.09 & 90.42 & 0.07 & 93.50 & 6.63 & 45.98 \\
        & FILT3R & 0.07 & 93.92 & 0.07 & 94.08 & 5.58 & 55.01 \\
        & Mem3R-CUT3R & 0.14 & 80.82 & 0.07 & 92.81 & 7.42 & 48.38 \\
        & Mem3R-TTT3R & 0.08 & 92.44 & \textbf{0.06} & \textbf{96.15} & 4.81 & 61.91 \\
        & AFG-Img & 0.07 & 94.60 & \underline{0.06} & 94.89 & 5.75 & 54.53 \\
        & AFG-Pose & {0.06} & {95.61} & 0.07 & 95.24 & 4.81 & 60.81 \\
        & ReCal3R & 0.06 & 94.75 & \underline{0.06} & 95.48 & 5.89 & 52.00 \\
        \midrule
        \multirow{4}{*}{\rotatebox[origin=c]{90}{KV-cache}}
        & LingBot-Map & \textbf{0.05} & \textbf{96.37} & 0.07 & \underline{95.79} & \underline{1.32} & \underline{92.08} \\
        & LingBot-Map\,v2 & \underline{0.05} & \underline{96.14} & 0.44 & 51.99 & \textbf{0.90} & \textbf{94.44} \\
        & HorizonStream & 0.47 & 85.60 & 0.12 & 91.01 & 2.07 & 84.06 \\
        & ABot-Recon & 0.06 & 95.11 & 0.11 & 92.20 & {1.41} & {91.41} \\
        \midrule
        \multirow{3.5}{*}{\rotatebox[origin=c]{90}{\shortstack{Recurrent\\(ours)}}}
        & LORE & 0.10 & 89.03 & 0.20 & 73.67 & 2.44 & 78.70 \\[1.5pt]
        & LORE-MG $\{1,3\}$ & 0.10 & 89.17 & 0.20 & 73.80 & 1.86 & 85.66 \\[1.5pt]
        & LORE-MG $\{1,3,5\}$ & 0.10 & 89.28 & 0.20 & 73.96 & 1.68 & 87.56 \\
        \bottomrule
    \end{tabular*}
\end{table}

\begin{figure}[t]
    \centering
    \includegraphics[width=0.95\columnwidth]{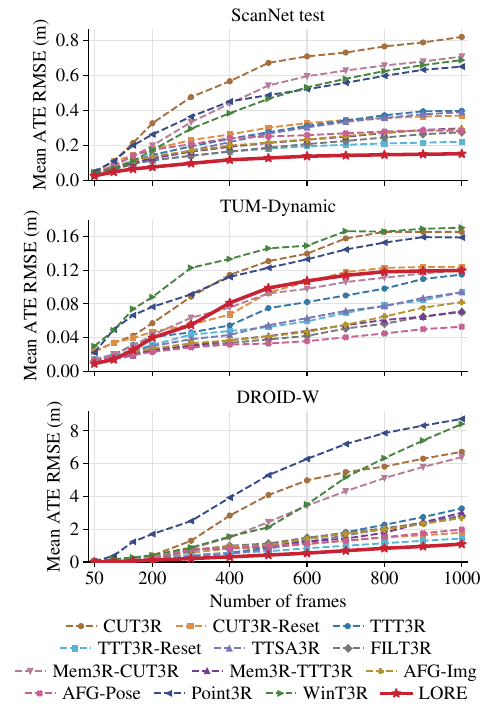}
    \caption{{Comparison of pose prediction.} LORE exhibits the least drift on ScanNet and DROID-W among the compared recurrent state methods. }
    \label{fig:pose-sweep-ate}
\end{figure}

\subsection{Analysis}
\label{sec:analysis}

\paragraph{Global vs. local context.}

\begin{figure*}[t]
    \centering
    \includegraphics[width=\textwidth]{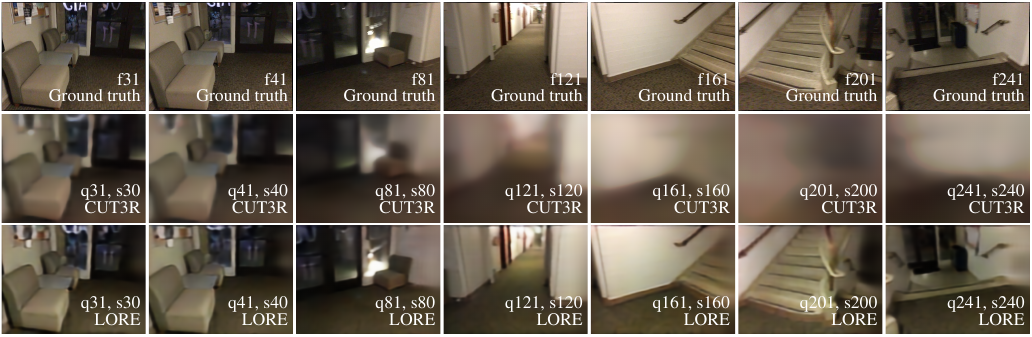}
    \caption{{Next-frame RGB prediction on a ScanNet test sequence from previous states.}
    Each column queries camera~$t$ using previous state at~$t-1$. CUT3R's reconstructions become blurry over time, while LORE maintains sharper reconstructions in the current camera views.}
    \label{fig:next-frame-rgb-query}
\end{figure*}
We evaluate ATE across sequence lengths on ScanNet and TUM-Dynamic, as in TTT3R, and compare recurrent state methods. We include Point3R~\citep{wu2025point3r} and WinT3R~\citep{li2025wint3r}, whose memory grows with sequence length.
LORE exhibits the least drift on ScanNet, while several recurrent baselines perform better on TUM-Dynamic (Fig.~\ref{fig:pose-sweep-ate}). In this compact scene, retaining global context may help refine pose estimates through implicit loop closure~\citep{wang2025cut3r,chen2026ttt3r} and improve robustness to moving objects. On DROID-W~\citep{li2026droidw}, a outdoor dataset with various dynamic objects, LORE again exhibits the least drift.

The next-frame RGB predictions in Fig.~\ref{fig:next-frame-rgb-query} illustrate the stability of LORE’s recurrent state over time. CUT3R's predictions become increasingly blurry, while LORE preserves scene structure in later frames. Together, these results suggest a trade-off: encoding global context can help when the camera revisits in a small scale scene, while prioritizing local geometry may make the state less prone to degradation over long trajectories in large scenes.

\paragraph{State overfitting.} Following TTT3R~\citep{chen2026ttt3r}, we test whether periodically resetting the recurrent state mitigates state overfitting. On KITTI, resetting LORE's state every 100 frames reduces ATE from 18.63 to 17.86\,m, while both translational and rotational RPE change little. 
The smaller ATE improvement compared with CUT3R and TTT3R~(Tab.~\ref{tab:pose_summary}) suggests that state overfitting may be less pronounced in LORE.

\subsection{Ablation Study}
\label{sec:abl}
To validate our design choices, we train CUT3R and all cumulative variants from scratch on TartanAir V1, ScanNet, and Waymo with 4-frame clips, then evaluate on the ScanNet and KITTI-360 validation split. Because inaccurate Sim(3) alignment can make ATE less informative, we use rotational multi-distance RPE (M-RPE), averaged over trajectory segments. As shown in Table~\ref{tab:ablation}, relative pose and local cross-view point map supervision substantially reduce adjacent-frame $\mathrm{RPE}_r$. Using $L_1$ translation and geodesic rotation losses improves $\mathrm{M\text{-}RPE}_r$, with further gains from scale-invariant supervision. Five pose queries provide modest additional improvements. Pose-composition supervision further reduces $\mathrm{M\text{-}RPE}_r$ on both sets.

\subsection{Runtime Evaluation}
\label{sec:runtime}
We evaluate runtime and memory efficiency using the ABot-Recon's protocol, excluding input processing. As shown in Table~\ref{tab:runtime}, LORE has the fewest parameters, the lowest peak VRAM, and the highest throughput among the compared methods. Disabling the cross-view point map head at inference further increases throughput to 36.94 FPS.
\begin{table}[t]
    \centering
    \scriptsize
    \setlength{\tabcolsep}{1.5pt}
    \caption{Cumulative ablation on the ScanNet and KITTI-360 validation subsets. Bold marks the best value in each column.}
    \label{tab:ablation}
    \begin{tabular*}{\columnwidth}{@{\extracolsep{\fill}}lcccc@{}}
        \toprule
        & \multicolumn{2}{c}{ScanNet val} & \multicolumn{2}{c}{KITTI-360 val} \\
        \cmidrule(lr){2-3}\cmidrule(l){4-5}
        Cumulative change & $\mathrm{M\text{-}RPE}_r^{\circ}\downarrow$ & $\mathrm{RPE}_r^{\circ}\downarrow$& $\mathrm{M\text{-}RPE}_r^{\circ}\downarrow$& $\mathrm{RPE}_r^{\circ}\downarrow$\\
        \midrule
        CUT3R & 105.74 & 2.81 & 104.23 & 1.73 \\
        + Local supervision & 95.57 & 0.48 & 103.16 & 0.76 \\
        + $L_1$ transl., geodesic rot. & 58.82 & 0.35 & 75.79 & 0.56 \\
        + Scale-invariant & 47.08 & 0.34 & 67.98 & 0.45 \\
        + Five pose queries & 46.42 & \textbf{0.33} & 64.11 & 0.45 \\
        + Pose-composition loss & \textbf{42.19} & 0.33 & \textbf{62.18} & \textbf{0.40} \\
        \bottomrule
    \end{tabular*}
\end{table}

\begin{table}[t]
    \centering
    \scriptsize
    \setlength{\tabcolsep}{6pt}
    \caption{Streaming efficiency on KITTI-02 under BF16 autocast. LORE consistently achieves the best results.}
    \label{tab:runtime}
    \begin{tabular}{@{}lccc@{}}
        \toprule
        Method & Params. (B) & FPS $\uparrow$ & Peak VRAM (GiB)$\downarrow$ \\
        \midrule
        CUT3R                     &  0.793 & 31.80 & 4.52 \\
        TTT3R                     &  0.793 & 27.79 & 5.30 \\
        LingBot-Map               &  1.158 & 20.99 & 17.28 \\
        HorizonStream             &  1.211 & 9.94  & 10.59 \\
        ABot-Recon                &  1.001 & 27.24 & 7.28 \\
        \midrule
        LORE               &  \textbf{0.641} & \textbf{33.06} & \textbf{3.66} \\
        \bottomrule
    \end{tabular}
\end{table}
\section{Limitation}
\label{sec:limitation}
Prioritizing local geometry comes at the cost of retaining
historical context. As illustrated in
Fig.~\ref{fig:fixed-frame-rgb-query}, LORE gradually forgets
regions that leave the camera's field of view. In compact
scenes, where the camera may frequently revisit previously
observed regions, retaining such information can facilitate
implicit loop closure~\citep{chen2026ttt3r}. This may partly
explain why LORE falls behind the strongest recurrent
baselines in reconstruction on 7-Scenes and TUM-Dynamic,
and in pose estimation on TUM-Dynamic. Another trade off of relying solely on local memory is that pose errors can accumulate over time without correction, which can compromise the global consistency of the reconstruction. This could explain the observation on VBR, where LORE outperforms all recurrent baselines but still trails KV-cache methods in ATE.
This could be addressed by complementing local working
memory with a compact, persistent global memory in future work.

\section{Conclusion} 
\label{sec:conclusion}

We present LORE, a recurrent method for streaming geometry estimation that treats its fixed-size state as local geometric working memory. Supervision in the preceding camera frame encourages the state to encode nearby geometry and implicitly reanchor as the observer moves. In our experiments, LORE substantially improves pose and reconstruction accuracy over prior recurrent methods on long trajectories through large environments and shows less state degradation over time.
Prioritizing local geometry comes with a trade off. In compact scenes, the state can retain enough global context to support implicit loop closure when the camera revisits a region. Future work could explore how to combine LORE’s local states into a compact global representation to improve consistency across revisits and to use LORE for downstream robotics tasks.

\section*{Acknowledgments}
This work has been supported by Hightech Agenda Bayern and by University of Augsburg via the research program “Forschungspotenziale besser nutzen!”. We gratefully acknowledge the HPC resources provided by the Erlangen National High Performance Computing Center (NHR@FAU) of the Friedrich-Alexander-Universität Erlangen-Nürnberg (FAU) under the BayernKI project v119ee. BayernKI funding is provided by Bavarian state authorities.

\ifrssformat
    \clearpage
    \bibliographystyle{plainnat}
    \balance
    \bibliography{references}
\else
    {
        \balance
        \small
        \bibliographystyle{ieeenat_fullname}
        \bibliography{references}
    }
\fi

\end{document}